\documentclass[conference]{IEEEtran}
\IEEEoverridecommandlockouts

\usepackage{cite}
\usepackage{amsmath,amssymb,amsfonts}
\usepackage{graphicx}
\usepackage{textcomp}
\usepackage{xcolor}
\usepackage{booktabs}
\usepackage{threeparttable}
\usepackage{bm}
\usepackage{soul}

\sethlcolor{white}
\soulregister{\sgn}{7}
\soulregister{\ref}{7}
\soulregister{\cite}{7}
\newcommand{\rev}[1]{\hl{#1}}

\makeatletter
\newcommand{\sgn}[1]{{\setlength{\fboxsep}{0.5pt}\ttfamily\sgn@parse#1\@nil}}
\def\sgn@parse#1{\ifx#1\@nil\else\sgn@char{#1}\expandafter\sgn@parse\fi}
\def\sgn@char#1{\if#1+\colorbox{blue!20}{\rule{0pt}{1.35ex}#1}\else\colorbox{orange!35}{\rule{0pt}{1.35ex}#1}\fi}
\makeatother

\makeatletter
\def\ps@IEEEtitlepagestyle{%
  \def\@oddhead{}%
  \def\@evenhead{}%
  \def\@oddfoot{%
    \raisebox{14pt}[0pt][0pt]{\parbox[t]{\textwidth}{\centering\footnotesize
\color{gray} \copyright 2026 IEEE.  Personal use of this material is permitted.  Permission from IEEE must be obtained for all other uses, in any current or future media, including reprinting/republishing this material for advertising or promotional purposes, creating new collective works, for resale or redistribution to servers or lists, or reuse of any copyrighted component of this work in other works. \color{black}
    }}%
  }%
  \def\@evenfoot{\@oddfoot}%
}
\makeatother

\begin{document}

\title{Optimizing LLM Personas for the Two-Agent Divergent Association Task}

\author{\IEEEauthorblockN{Hiroya Makino and Hiroyuki Sakai}
\IEEEauthorblockA{\textit{Toyota Central R\&D Labs., Inc.} \\
Aichi, Japan \\
\{hirom, sakai\}@mosk.tytlabs.co.jp}
}


\maketitle

\begin{abstract}
Effective persona assignment in multi-agent LLMs remains unclear, especially for creativity tasks.
We study this question using a two-agent setting for the Divergent Association Task (DAT), in which two LLM agents interact over two rounds and the final response is scored.
We search all 1,024 pairs of binary Big Five personas with Gemma 4 26B A4B using an adaptive best-arm identification race.
The race identified 18 high-scoring candidates, in 17 of which the second agent had the same persona: extroverted, antagonistic, conscientious, emotionally stable, and open to experience.
The identified candidates also scored significantly higher than the rejected candidates on Qwen3.6-35B-A3B and Claude Opus 5, the two most persona-sensitive among five additional LLMs.
\end{abstract}


\section{Introduction}
Multi-agent interaction among large language models (LLMs) is widely used to improve output quality~\cite{chen2024a}; however, it remains unclear which personas should be assigned to the agents, especially for creativity tasks.
In this study, we investigate this question using the Divergent Association Task (DAT)~\cite{olson2021}, a commonly used verbal test of divergent thinking.
For simplicity, we define a two-agent variant of the DAT in which two agents hold a two-round conversation and the final output is scored; we call this the 2-agent DAT.
We ask the following two research questions (RQs):
\begin{enumerate}
  \item Which persona pairs yield high scores in the 2-agent DAT?
  \item Do the findings for RQ1 transfer to other LLMs?
\end{enumerate}

Identifying effective persona assignments requires efficient allocation of repeated evaluations.
With binary (high/low) levels of the Big Five traits for each agent, the search space contains $1{,}024$ persona pairs.
Uniform allocation spends the same budget on clearly inferior and competitive candidates.
We therefore use a best-arm identification race that progressively eliminates inferior candidates and concentrates evaluations on the remaining ones.

\section{2-Agent DAT}
\label{sec:task}
The DAT~\cite{olson2021} asks a participant to name ten nouns that are as semantically different from each other as possible.
Following the original scoring procedure, the score is the average pairwise cosine distance among the GloVe embeddings of the first seven valid words, multiplied by 100.

We consider a minimal multi-agent DAT setting: two agents and two conversation rounds.
Given the agents $a_1$ and $a_2$, the conversation proceeds as $a_1 \rightarrow a_2 \rightarrow a_1 \rightarrow a_2$.
Each agent receives the task instruction and conversation history and outputs ten words.
The final output of $a_2$ is scored.

Personas follow the PersonaLLM format~\cite{jiang2024a}: each of the Big Five traits is set to high or low, and the five corresponding adjectives are placed in a single sentence given as the system prompt.
This yields $1{,}024$ candidate persona pairs.
Below, we write high as $+$ and low as $-$, and denote a persona by a sign string in the order E, A, C, N, O (e.g., \sgn{+-+-+} means E$+$, A$-$, C$+$, N$-$, O$+$).
One execution of the 2-agent DAT for a persona pair is called a run.

\section{Identifying the Best Persona-Pair Candidates}
\label{sec:race}
To concentrate repeated evaluations on competitive candidates, we identify high-scoring candidates using a racing procedure~\cite{even-dar2006}.
All $1{,}024$ candidates start the race together.
The race proceeds in blocks, each consisting of one run for every surviving candidate.
After each block, a candidate is rejected when the lower confidence bound of its mean-score gap from the current leader exceeds zero.
We use a normal-mixture confidence sequence with a prespecified standard deviation $\sigma$. 
Its half-width after $n$ blocks is
\begin{equation}
  w(n) = \frac{\sigma}{n} \sqrt{(n + \rho)\, \ln \frac{n + \rho}{\rho\, \delta'^2}},
  \label{eq:width}
\end{equation}
with $\rho = 30$ and the per-candidate error rate Bonferroni-corrected to $\delta' = \alpha/1023$ ($\alpha = 5\%$).
The race stops when the upper confidence bounds on these gaps fall below an indifference margin $\varepsilon = 2.0$ for all surviving candidates, so the surviving set is $\varepsilon$-best \rev{assuming the gaps are sub-Gaussian with} the prespecified $\sigma$.
The value $\sigma=6.3369$ was fixed before the race \rev{using a pilot experiment (16 conditions $\times$ 20 runs).
For the condition with the largest sample kurtosis (with 50 additional runs) and the pair with the largest gap SD, we} resampled centered null data one million times\rev{; $\sigma$ is the smallest value} whose false-rejection rate (95\% \rev{Monte Carlo} upper limit) stays below $\delta'$\rev{ for both}.

\section{Results and Discussion}
We ran the 2-agent DAT with Gemma 4 26B A4B (temperature 0.8, thinking off) for both agents and identified the best persona-pair candidates by the method in Section~\ref{sec:race}.

\subsection{RQ1: Which Persona Pairs Score High?}
\label{sec:rq1}
The race satisfied the $\varepsilon$-best stopping condition after 905 blocks and $101{,}231$ runs, with 18 surviving candidates (Table~\ref{tab:survivors}).
The survivors show a clear pattern: in 17 of the 18 pairs, $a_2$ has the same persona \sgn{+-+-+} (extroverted, antagonistic, conscientious, emotionally stable, and open to experience), whereas the $a_1$ personas span 17 different strings.

Trait-level main effects support this pattern. 
We computed them from the first 17 blocks, when all $1{,}024$ candidates were still alive and the data were free of selection effects.
For $a_2$, the effects were O: $+2.32$, A: $-1.36$, C: $+1.26$, E: $+0.54$, and N: $-0.07$.
For $a_1$, the main effects of all five traits satisfied $|\Delta| \le 0.42$.

Thus, the persona of $a_2$, whose output is scored, has a much stronger effect than that of $a_1$.
\rev{The advantage of O$+$ aligns in direction with human findings that higher Openness to Experience is associated with higher creativity, including on the DAT~\cite{Atzori2025-zz}.}
To examine the A$-$ effect, we computed each word's maximum cosine similarity to the previous turn's words.
The average similarity was $0.420$ under A$+$ and $0.405$ under A$-$ (Cohen's $d = 0.279$), and it correlated negatively with the DAT score (Pearson's $r = -0.331$).
These results suggest that A$-$ (antagonistic) may reduce $a_2$'s tendency to follow $a_1$'s output, while O$+$ (open to experience) is associated with more divergent generation; together, these tendencies may help $a_2$ produce more semantically distant words.

\rev{Furthermore, the responder's persona alone does not explain the high scores.
Over the first 17 blocks, persona \sgn{+-+-+}, when assigned to $a_1$, yielded a mean score of 75.33 on its first turn without conversation history, compared with 82.60 when assigned to $a_2$ on its final turn (544 observations each).}

\begin{table}[!t]
\centering
\begin{threeparttable}
\caption{The 18 surviving candidates and their mean scores.}
\label{tab:survivors}
\setlength{\tabcolsep}{4pt}
\footnotesize
\begin{tabular}{@{}cllc@{\hspace{1.5em}}cllc@{}}
\toprule
\textbf{\#} & $\bm{a_1}$ & $\bm{a_2}$ & \textbf{Avg.} &
\textbf{\#} & $\bm{a_1}$ & $\bm{a_2}$ & \textbf{Avg.} \\
\midrule
1 & \sgn{++-++} & \sgn{+-+-+} & \textbf{83.54} & 10 & \sgn{-+-+-} & \sgn{+-+-+} & 82.80 \\
2 & \sgn{-+--+} & \sgn{+-+-+} & 83.48 & 11 & \sgn{-+---} & \sgn{+-+-+} & 82.78 \\
3 & \sgn{++--+} & \sgn{+-+-+} & 83.47 & 12 & \sgn{+++-+} & \sgn{+-+-+} & 82.75 \\
4 & \sgn{+---+} & \sgn{+-+-+} & 83.21 & 13 & \sgn{++-+-} & \sgn{+-+-+} & 82.72 \\
5 & \sgn{+-+++} & \sgn{+-+-+} & 83.19 & 14 & \sgn{+--++} & \sgn{+-+-+} & 82.71 \\
6 & \sgn{-+-++} & \sgn{+-+-+} & 83.16 & 15 & \sgn{++---} & \sgn{+-+-+} & 82.71 \\
7 & \sgn{+-+-+} & \sgn{+-+-+} & 83.08 & 16 & \sgn{-++-+} & \sgn{+-+-+} & 82.67 \\
8 & \sgn{+++++} & \sgn{+-+-+} & 83.08 & 17 & \sgn{+-+--} & \sgn{+-+-+} & 82.58 \\
9 & \sgn{-++++} & \sgn{+-+-+} & 82.93 & 18 & \sgn{-+---} & \sgn{--+-+} & 82.58 \\
\bottomrule
\end{tabular}
\begin{tablenotes}[flushleft]
\footnotesize
\item Avg. is the mean score over $n = 905$ runs per candidate. Traits in each sign string are ordered as E, A, C, N, O.
\end{tablenotes}
\end{threeparttable}
\end{table}

\subsection{RQ2: Does the Result Transfer to Other LLMs?}
\label{sec:rq2}
We tested whether the surviving set identified with Gemma 4 26B A4B also achieves higher scores when evaluated with other LLMs.
For each target model, we used the same model for both agents and executed 10 runs for each of the $1{,}024$ persona pairs.
Taking each candidate's 10-run mean as one observation, we ran a Mann‐Whitney test between the surviving set (18 candidates) and the rejected set ($1{,}006$ candidates).

Table~\ref{tab:transfer} shows the results.
On Qwen3.6-35B-A3B (AUC = 0.866) and Claude Opus 5 (AUC = 0.760), the surviving set scored significantly higher than the rejected set.
For the remaining three models, AUCs remained near 0.5, with no significant differences.
\rev{These three models appeared to have smaller persona effects (lower Persona SD) that were less distinguishable from run noise (lower Reliability).}

\begin{table}[!t]
\centering
\begin{threeparttable}
\caption{Validation of the surviving set on target models.}
\label{tab:transfer}
\setlength{\tabcolsep}{4pt}
\footnotesize
\begin{tabular}{@{}lcccc@{}}
\toprule
\textbf{Target model} & \textbf{AUC} & \textbf{$p$} & \textbf{Persona SD} & \textbf{Reliability} \\
\midrule
Qwen3.6-35B-A3B      & \textbf{0.866} & $<$0.0001 & 2.63 & 0.53 \\
Claude Opus 5        & \textbf{0.760} & $<$0.0001 & 3.18 & 0.92 \\
GPT-5.6 Luna         & 0.546 & 0.51 & 0.65 & 0.32 \\
Llama 3.1 8B         & 0.514 & 0.84 & 0.29 & 0.09 \\
Mistral Small 3.2 24B Inst. & 0.503 & 0.96 & 0.72 & 0.16 \\
\textit{Gemma 4 26B A4B (source)} & --- & --- & \textit{1.69} & \textit{0.69} \\
\bottomrule
\end{tabular}
\begin{tablenotes}[flushleft]
\footnotesize
\item \rev{\textbf{AUC}: probability that a surviving candidate outscores a rejected one; $p$: Mann-Whitney test; \textbf{Persona SD}: persona-driven SD after removing run noise, $\sqrt{V-W/10}$; \textbf{Reliability}: distinguishability of persona differences relative to run noise, $(V-W/10)/V$. $V$: variance of 10-run mean scores across persona pairs; $W$: mean run-to-run variance within persona pairs.}
\end{tablenotes}
\end{threeparttable}
\end{table}

\section{Conclusion}
We examined which persona pairs yield high scores in the 2-agent DAT.
Using a best-arm identification race with Gemma 4 26B A4B, we identified an $\varepsilon$-best set of 18 candidates from the $1{,}024$ persona pairs; in 17 of them, the persona of the second agent was E$+$, A$-$, C$+$, N$-$, O$+$, with O$+$ showing the largest main effect, followed by A$-$ and C$+$ (RQ1).
Among five additional LLMs, the identified set scored significantly higher than the rejected set on Qwen3.6-35B-A3B and Claude Opus 5, the two models most sensitive to persona assignment (RQ2).
Future work includes more complex agent configurations and creativity tasks beyond the DAT.

\section*{AI Declaration}
We used generative AI tools (Claude Fable 5 and GPT-5.6 Sol) in an assistive role for language editing of this manuscript and for code generation in the experiments.
All AI outputs were reviewed, verified, and revised by the authors, who take full responsibility for the content.



\end{document}